\documentclass[10pt,twocolumn,letterpaper]{article}

\usepackage[pagenumbers]{cvpr}

\usepackage{currfile} 

\usepackage{caption} 

\definecolor{cvprblue}{rgb}{0.21,0.49,0.74}
\usepackage[pagebackref,breaklinks,colorlinks,allcolors=cvprblue]{hyperref}

\title{
Beyond a Single Score: No-reference Multi-dimensional Geometric Quality Assessment of Denoised Point Clouds
}

\author{
Yanke Li \quad
Haoran Xu \quad
Weiqing Li \quad
Zhiyong Su\thanks{Corresponding author.}\\
Nanjing University of Science and Technology
}

\begin{document}

\maketitle

\begin{abstract}
Point cloud denoising aims to suppress noise and outliers while preserving the underlying geometric structure. 
However, whether in a full-reference or no-reference manner, existing geometric quality assessment methods for denoised point clouds predominantly rely on a single overall metric. 
Consequently, they fail to pinpoint specific geometric defects in denoised point clouds, offering limited guidance for the design and optimization of denoising algorithms. 
In this paper, we argue that the geometric quality of denoised point clouds should be assessed across four complementary dimensions: cleanliness, structural fidelity, surface fidelity, and sampling regularity. 
Accordingly, we first employ a multimodal large language model (MLLM) to construct a multi-dimensional geometric quality assessment dataset (MDG-Set) for denoised point clouds, which contains four-dimensional quality scores, a summary quality score, and textual rationales for geometric defects. 
Then, we propose a multi-dimensional geometric quality assessment network MDGQA-Net to evaluate geometric quality of denoised point clouds across the four dimensions, without requiring clean ground-truth.
Furthermore, to help MDGQA-Net learn richer geometric quality representations, we introduce a MLLM-assisted multimodal teacher (MAMT) that integrates 3D point clouds, 2D projections, and textual rationales to guide the MDGQA-Net through feature and score distillation.
Moving beyond existing single-score evaluation metrics, our framework offers a no-reference and interpretable paradigm for fine-grained geometric quality assessment of denoised point clouds.
\end{abstract}
\section{Introduction}
\label{sec:introduction}
\begin{figure}[t]
    \centering
    \includegraphics[width=\columnwidth]{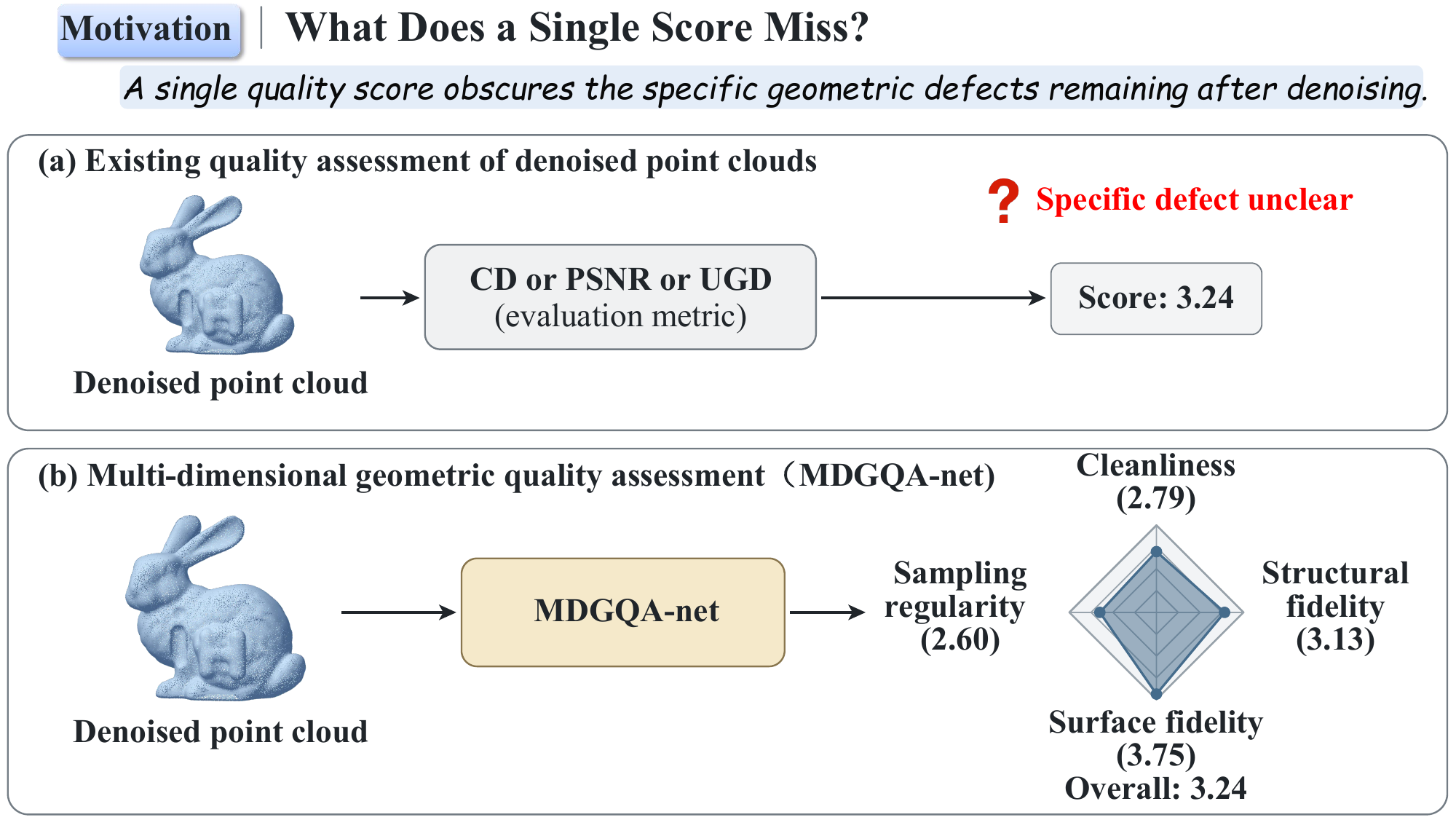}
    \caption{
        Motivation of no-reference multi-dimensional
        geometric quality assessment.
    }
    \label{fig:motivation}
\end{figure}
Point cloud denoising is essential in 3D geometry processing. It removes noise and outliers while restoring fine geometric structures for downstream tasks such as 3D surface reconstruction. 
Geometric quality assessment of denoised point clouds aims to measure the fidelity of geometric recovery. Existing evaluation methods fall into two main categories. Full-reference metrics, such as Chamfer Distance (CD) ~\cite{fan2017point} and Peak Signal-to-Noise Ratio (PSNR) ~\cite{tian2017geometric}, compute geometric errors against clean ground-truth point clouds. 
In contrast, no-reference methods such as Unsupervised Geometric Distance (UGD) ~\cite{su2026ugd} estimate geometric deviations directly from the denoised point cloud itself. 
However, both paradigms only output a single overall score, as illustrated in Fig.~\ref{fig:motivation}. 
In practice, a single score cannot tell whether the denoised results meet high-precision reconstruction needs, nor can it guide the design and optimization of denoising algorithms.
Therefore, it is imperative to evaluate the geometric quality of denoised point clouds across multiple complementary dimensions.

Meanwhile, recent methods in general point cloud quality assessment (PCQA) have begun to incorporate geometric structures, color attributes, or distortion cues from multiple perspectives~\cite{zhang2022no,zhou2024blind,shan2023gpa}. 
Yet these methods primarily target human visual perception. 
In contrast, evaluating denoised point clouds focuses on high-precision 3D geometric recovery. 
It requires explicitly disentangling degradations across distinct geometric attributes, which makes general PCQA methods ill-suited for this task.

To bridge this gap, we argue that the geometric quality of denoised point clouds should be assessed across four complementary dimensions \textbf{cleanliness}, \textbf{structural fidelity}, \textbf{surface fidelity}, and \textbf{sampling regularity} with detailed criteria defined in Sec.~\ref{sec:scoring_criteria}. 
To this end, we propose a Multi-dimensional Geometric Quality Assessment Network (MDGQA-Net), a no-reference model that evaluates denoised point clouds across the four dimensions.
MDGQA-Net samples overlapping local patches and uses a Cross-Scale Geometric Encoder (CSGE) to extract multiscale geometric features and dimension-specific representations.
A Patch Quality Scoring (PQS) module then predicts dimension-specific and overall patch quality scores.
Finally, point cloud-level quality scores are obtained through a Point Cloud Score Aggregation (PCSA) module.
Furthermore, we construct an MLLM-assisted Multimodal Teacher (MAMT) that integrates 3D geometry, multi-view projections, and textual scoring rationales to supervise representation learning and quality prediction in MDGQA-Net through feature and score distillation, respectively.
However, manually annotating such multi-dimensional quality scores at scale is prohibitively expensive. 
To address this challenge, we leverage an MLLM to construct a multi-dimensional geometric quality assessment dataset (MDG-Set) for denoised point clouds, supporting the training of MAMT. 
Moving beyond single-score evaluation, our framework establishes a no-reference and interpretable paradigm for fine-grained geometric quality assessment of denoised point clouds.We assess denoised point clouds across different geometric dimensions and identify remaining geometric defects.
Our main contributions are summarized as follows:
\begin{itemize}

    \item To the best of our knowledge, we are the first to evaluate the geometric quality of denoised point clouds across multiple dimensions. To achieve this, we propose a no-reference network (MDGQA-Net) to predict the multi-dimensional geometric quality of denoised point clouds at both local and global levels.

    \item We utilize an MLLM to construct a multi-dimensional geometric quality assessment dataset (MDG-Set). The MLLM generates multi-dimensional quality scores along with textual defect rationales at low annotation cost.

    \item We propose an MAMT to guide the training of MDGQA-Net. By fusing 3D point clouds, 2D projections, and textual rationales, MAMT helps MDGQA-Net learn richer multi-dimensional geometric quality information via feature and score distillation.

\end{itemize}

\section{Related Work}
\label{sec:related_work}

\subsection{Quality Assessment for Denoised Point Clouds}
\label{sec:related_work_denoising}

Depending on whether clean ground-truth point clouds are required during evaluation, existing quality assessment methods for denoised point clouds can be categorized into full-reference and no-reference evaluation. 
Full-reference evaluation typically employs CD and PSNR to compute geometric errors between denoised and clean ground-truth ~\cite{luo2021score,mao2022pd}, but its reliance on clean references limits its applicability in real-world noisy scenarios. 
To overcome this limitation, no-reference evaluation estimates quality directly from the denoised point cloud.
Notably, UGD~\cite{su2026ugd} measures discrepancies between denoised results and learned clean geometric priors without paired references. 
However, both paradigms reduce denoising quality to a single overall score. 
They cannot explain the specific geometric defects in denoised point clouds.
To address this limitation, our no-reference method predicts separate scores across multiple geometric dimensions to diagnose specific defects in denoised point clouds.

\subsection{Multi-dimensional Point Cloud Quality Assessment}
\label{sec:related_work_multidimensional}

General PCQA primarily targets perceptual visual quality. 
Recently, several studies have begun to model visual distortions from multiple attribute cues. 
Specifically, some methods extract features across geometry, color, structure, and texture domains to predict overall visual quality via multi-attribute fusion or auxiliary distortion identification~\cite{zhang2022no,zhou2024blind,shan2023gpa,qiu2026mdm,li20253drmf,guo2024wave,zhou2024deciphering}. 
Other studies employ multi-view contrastive pretraining or multimodal models to improve quality representation and distortion diagnosis~\cite{shan2024contrastive,wang2026pointq,zhang2025mm,liu2025clip,zhang2024lmm,gupta2025pit}.
However, these methods focus on general visual quality involving color and texture attributes. 
Thus, they are ill-suited for evaluating the high-precision 3D geometric recovery required in point cloud denoising.
Tailored to point cloud denoising, our method focuses on pure 3D geometric properties. 
It directly predicts local and global scores across four dimensions for fine-grained geometric quality assessment.
\section{Multi-dimensional Geometric Quality Assessment Dataset}
\label{sec:Multi-dimensional Geometric Quality Assessment Dataset}

\begin{figure*}[t]
    \centering
    \includegraphics[width=\textwidth]{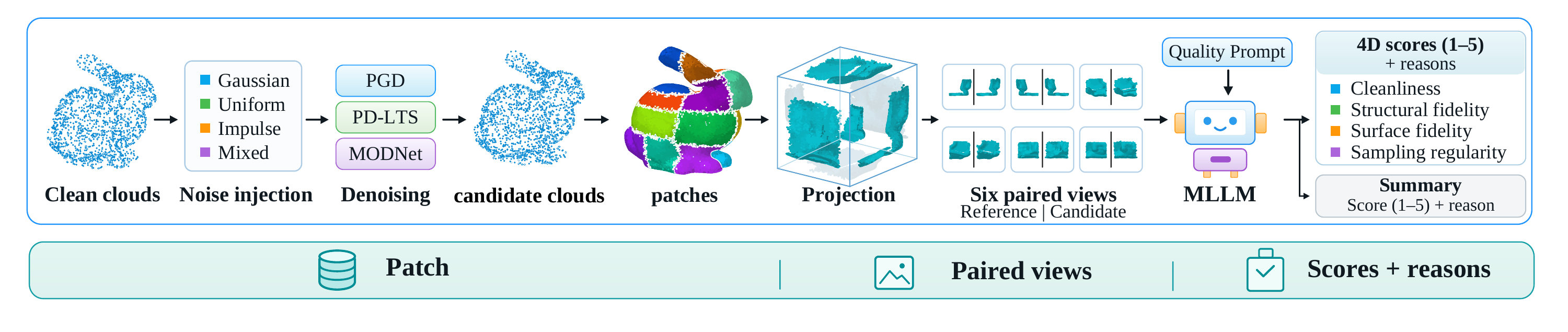}
    \caption{Overview of MDG-Set construction. Clean point clouds are corrupted and denoised to generate candidates, paired with clean references, and rendered from six canonical views. An MLLM annotates dimension-specific and summary quality scores with textual rationales.}
    \label{fig:dataset_construction}
\end{figure*}

Multi-dimensional geometric quality assessment for denoised point clouds requires predicting both dimension-specific quality scores and an overall quality score. 
However, manually annotating large-scale denoised point clouds across multiple dimensions incurs prohibitive time and labor costs. 
To address this, we leverage an MLLM to construct MDG-Set, which jointly provides multi-dimensional quality scores, summary quality scores, and corresponding textual rationales to support subsequent quality prediction and feature learning, as illustrated in Fig.~\ref{fig:dataset_construction}.

\subsection{MLLM Evaluation Input Generation}
\label{sec:MLLM Evaluation Input Generation}

MLLM cannot directly process 3D point clouds, but they possess strong 2D visual perception capabilities~\cite{zhang2026stimuli,zhang2026benchmarking,zhang2026profocus}. Therefore, we project 3D point clouds into 2D images, enabling the MLLM to assess the geometric quality of denoised point clouds through visual comparison. 
To this end, we first generate denoised point clouds under diverse noise conditions and denoising algorithms.
Subsequently, we partition them into local patch samples, pair them with clean ground-truth reference point clouds, and render them into multi-view projection images as evaluation inputs for the MLLM.

First, we select 15 clean ground-truth point clouds from the Point Cloud Upsampling Network (PU-Net) ~\cite{yu2018pu} dataset and corrupt each with Gaussian, impulse, uniform, and mixed noise across five intensity levels, respectively, yielding 300 noisy point clouds. 
These noisy inputs are processed by three denoising methods, Multi-offset Denoising Network (MODNet) ~\cite{huang2022modnet}, PD-LTS~\cite{mao2024denoising}, and PGD~\cite{guo2026guiding} to obtain 900 denoised point clouds spanning diverse noise types, degradation severities, and algorithm-induced quality variations.
We further sample 16 overlapping local patches (each containing 4,096 points) from each denoised point cloud to cover its entire surface. 
Meanwhile, we extract the corresponding reference patches from the same spatial regions of the clean ground-truth point cloud. 
Finally, this process yields 14,400 paired local evaluation samples and 900 paired global evaluation samples.

Next, for each local patch pair and point cloud pair, we render the clean and denoised point clouds along six canonical directions ($\pm X, \pm Y, \pm Z$) into $224 \times 224$ orthographic projection images. Along each direction, the paired clean and denoised views are placed side by side. 
All paired views share identical coordinate transformations, viewing scales, and rendering parameters. 
This ensures that the MLLM can directly compare geometric differences before and after denoising under consistent viewing conditions.

\subsection{MLLM Multi-dimensional Quality Annotation}
\label{sec:scoring_criteria}
To obtain decoupled quantitative ratings across individual dimensions and overall quality, we design a structured prompt for the offline annotation model Qwen3.7-Plus. 
Specifically, targeting common geometric defects in denoised point clouds, the prompt defines the scoring criteria for four complementary and decoupled quality dimensions as follows (see the Appendix for the full prompt):

\begin{itemize}
    \item \textbf{Cleanliness}: Evaluates the removal of residual noise and outliers. It checks whether the denoised points adhere cleanly to the surface without random positional jitter or discrete noise residuals.
    \item \textbf{Structural Fidelity}: Evaluates the preservation of salient geometric structures and fine details. It checks whether original edges and detailed features are retained without sharp-edge blunting or corner weakening caused by over-smoothing.
    \item \textbf{Surface Fidelity}: Evaluates the restoration of the local surface shape and position. It checks whether the denoised surface avoids global displacement, shrinkage, expansion, or bending deformation.
    \item \textbf{Sampling Regularity}: Evaluates the spatial distribution of points over the underlying surface, focusing on local sampling uniformity, the presence of sampling gaps, and undesirable point clustering or density fluctuations.
\end{itemize}

Following these criteria, the MLLM inspects the paired multi-view projections for each local patch and global point cloud. 
It then outputs four dimension-specific quality scores, an summary quality score reflecting holistic defect severity, and the corresponding scoring rationales. 
All scores are assigned on a continuous $1$--$5$ scale, where higher values indicate better quality, and are linearly normalized to the $[0, 1]$ range after annotation.

\section{Method}
\label{sec:method}

\begin{figure*}[!t]
    \centering
    \includegraphics[width=\textwidth]{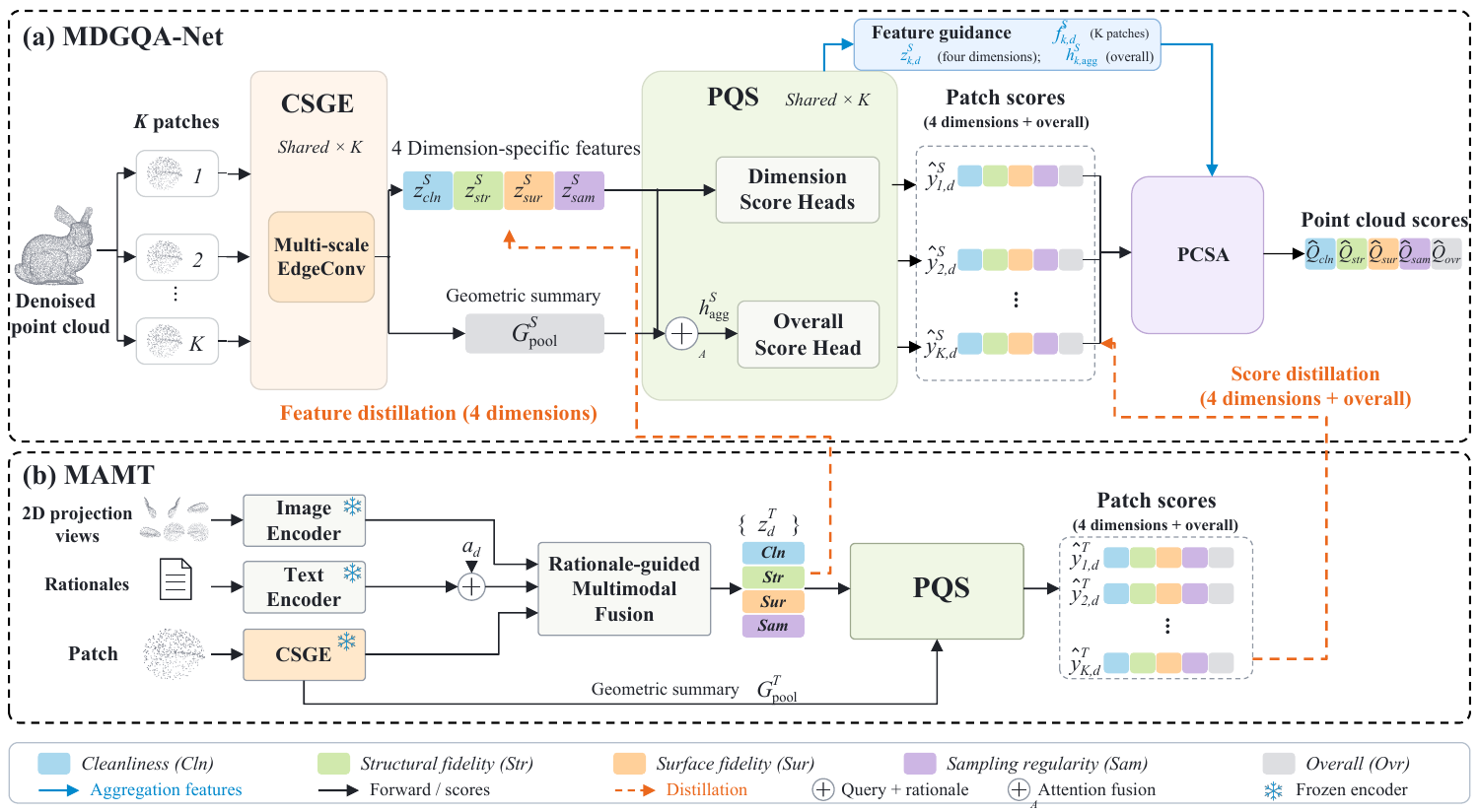}
    \caption{Overview of the proposed framework.
    (a) MDGQA-Net predicts patch-level quality scores and aggregates them
    into point-cloud scores. 
    (b) MAMT provides multimodal supervision through feature and score
    distillation only during training.
   }
    \label{fig:overview}
\end{figure*}

We propose MDGQA-Net, a no-reference multi-dimensional geometric quality assessment
network for denoised point clouds.
To facilitate its training, we develop MAMT to provide multimodal supervision, as illustrated in
Fig.~\ref{fig:overview}.
MDGQA-Net predicts scores for four geometric quality dimensions and an overall
quality score for each patch, and further produces the corresponding
point cloud-level scores.

\subsection{Multi-dimensional Geometric Quality Assessment Network (MDGQA-Net)}
\label{sec:quality_assessment_network}
\label{sec:student_network}

The MDGQA-Net first partitions the input point cloud into $K$ overlapping patches, each with $N$ points. 
For each patch, the Cross-Scale Geometric Encoder (CSGE) extracts quality-aware features by capturing geometric information at different scales. 
These features are then fed into the PQS module to predict the quality score of each patch. 
Finally, the PCSA module aggregates the patch-level scores to produce the overall quality score of the entire point cloud for each assessment dimension.
We use the superscript $S$ to denote the features and predictions of MDGQA-Net.

\textbf{Cross-Scale Geometric Encoder.}
We adopt a three-layer multi-scale EdgeConv backbone~\cite{wang2019dynamic}
to capture local geometry through dynamic graphs with different neighborhood sizes.
We concatenate the outputs of all layers to obtain point features
$F \in \mathbb{R}^{N \times D}$.
Four learnable queries attend to $F$ to produce
$\{z_d^S\}_{d \in \mathcal{D}}$.
Each query corresponds to one quality dimension: cleanliness, structural fidelity,
surface fidelity, or sampling regularity.
We also apply average and max pooling over the point dimension to obtain
a geometric summary feature for each patch:
\begin{equation}
    G_{\mathrm{pool}}^S = \operatorname{LN}\!\left(
    \operatorname{MeanPool}(F) + \operatorname{MaxPool}(F)\right),
    \label{eq:patch_summary}
\end{equation}
where LN denotes layer normalization.
We pretrain CSGE on synthetic noisy patches using a pairwise ranking
objective~\cite{burges2005learning}, providing an initialization for subsequent
multidimensional quality assessment.
During patch-level training, CSGE remains unfrozen, and all its
parameters are jointly optimized with the PQS module.

\textbf{Patch Quality Scoring.}
We use PQS to predict four dimension-specific quality scores and
an overall quality score for each patch.
To construct the overall quality representation, we fuse the four
dimension-specific representations $\{z_d^S\}_{d\in\mathcal D}$
with the pooled geometric summary feature $G_{\mathrm{pool}}^S$.
Denoting these five features as $\{x_m^S\}_{m=1}^{5}$,
we compute their attention weights using a learnable query $\bar q^S$:
\begin{equation}
    \begin{aligned}
        e_m^S &= (w_a^S)^\top\tanh\!\left(
            W_x^S x_m^S+W_q^S\bar q^S
        \right), \\
        \alpha_m^S &=
        \frac{\exp(e_m^S)}{\sum_{j=1}^{5}\exp(e_j^S)},
    \end{aligned}
    \label{eq:overall_attention}
\end{equation}
where $W_x^S$, $W_q^S$, and $w_a^S$ are learnable parameters
shared across the input features, respectively.
We then aggregate the features, add the query through a residual
connection, and apply layer normalization:
\begin{equation}
    h_{\mathrm{agg}}^S =
    \operatorname{LN}\!\left(
        \bar q^S+\sum_{m=1}^{5}\alpha_m^S x_m^S
    \right).
    \label{eq:overall_fusion}
\end{equation}

We predict dimension-specific scores from $z_d^S$ and the overall
score from $h_{\mathrm{agg}}^S$ using separate two-layer MLP heads
with GELU activation:
\begin{equation}
    \begin{aligned}
        \hat y_d^S
        &= \sigma\!\left(H_d^S(z_d^S)\right), \\
        \hat y_{\mathrm{ovr}}^S
        &= \sigma\!\left(
            H_{\mathrm{ovr}}^S(h_{\mathrm{agg}}^S)
        \right),
    \end{aligned}
    \label{eq:local_prediction}
\end{equation}
where $d\in\mathcal D$, and $\sigma$ denotes the sigmoid function.
We jointly supervise all outputs with MDG-Set annotations,
using the separately annotated comprehensive score for overall quality.

\textbf{Point Cloud Score Aggregation.}
We aggregate PQS patch scores using learned weights for
point cloud-level quality assessment.
For each output
$d\in\widetilde{\mathcal D}=\mathcal D\cup\{\mathrm{ovr}\}$,
we use $f_{k,d}^S=z_{k,d}^S$ for dimension-specific quality
and $f_{k,\mathrm{ovr}}^S=h_{k,\mathrm{agg}}^S$ for overall quality.
We apply layer normalization without learnable scale or bias
to obtain $\bar f_{k,d}^S$, then use a separate two-layer
MLP $W_d$ with ReLU activation for each output
to predict the aggregation weights:
\begin{equation}
    \beta_{k,d}=\sigma\!\left(W_d(\bar f_{k,d}^S)\right),
    \qquad
    \omega_{k,d}=
    \frac{\beta_{k,d}}{\sum_{j=1}^{K}\beta_{j,d}}.
    \label{eq:cloud_weights}
\end{equation}
The weighted sum of PQS patch scores gives the
point cloud-level prediction:
\begin{equation}
    \hat Q_d=
    \sum_{k=1}^{K}\omega_{k,d}\hat y_{k,d}^S
    \in[0,1].
    \label{eq:cloud_aggregation}
\end{equation}
Each output learns separate weights to emphasize
quality-relevant local regions.

After patch-level training, we freeze CSGE and PQS
and optimize only the five aggregation weight heads.
The point cloud-level training objective is
\begin{equation}
    \mathcal L_{\mathrm{cloud}}=
    \mathcal L_{\mathrm{reg}}
    +\lambda_{\mathrm{rank}}\mathcal L_{\mathrm{ListMLE}}
    +\lambda_w\mathcal L_w,
    \label{eq:cloud_loss}
\end{equation}
where $\mathcal L_{\mathrm{reg}}$ applies
Smooth-$L_1$ regression~\cite{girshick2015fast}
to the corresponding point cloud-level labels, using the
MLLM-generated comprehensive score as the overall target.
$\mathcal L_{\mathrm{ListMLE}}$~\cite{xia2008listwise}
supervises the ranking of denoised candidates from
the same noisy input.
$\mathcal L_w$ averages
$D_{\mathrm{KL}}(\boldsymbol\omega_d\Vert\mathcal U_K)$
over point clouds and outputs to discourage concentrated weights,
where $\boldsymbol\omega_d$ denotes the patch weight vector
and $\mathcal U_K$ is uniform over the $K$ patches.

\subsection{MLLM-Assisted Multimodal Teacher Network (MAMT)}
\label{sec:teacher_network}

We develop MAMT to integrate geometric, visual, and textual information,
supervising MDGQA-Net through feature and score distillation.
We use the superscript $T$ to denote the MAMT features and predictions.

\textbf{Rationale-Guided Multimodal Fusion.}
Given a denoised patch, the pretrained CSGE extracts four
dimension-specific geometric features and a pooled summary
$G_{\mathrm{pool}}^T$ following Eq.~\eqref{eq:patch_summary}.
We encode six orthographic views and dimension-specific
scoring rationales using image and text encoders, respectively.
We project geometric, visual, and textual features into a
shared space via linear projections and layer normalization.
View and modality embeddings distinguish the visual features
$v_1^T,\ldots,v_6^T$ and geometric features $\tilde g_d$.

For each quality dimension, we use the scoring rationale to guide
the retrieval of relevant visual and geometric information.
Specifically, we add the available rationale feature to a learnable
dimension-specific query $a_d$, yielding
$q_d^T=a_d+m_d\varphi_r(r_d)$,
where, $r_d$ denotes the encoded scoring rationale,
$\varphi_r$ is the text projection, and
$m_d\in\{0,1\}$ indicates whether the rationale is available.
We combine the six 2D projection features with the corresponding
geometric feature to form
$M_d^T=[v_1^T,\ldots,v_6^T,\tilde g_d]$.
Using $q_d^T$ as the query and $M_d^T$ as the keys and values,
we obtain the fused representation:
\begin{equation}
    \begin{aligned}
        u_d &=
        \operatorname{LN}\!\left(
            \tilde g_d+
            \operatorname{Attn}(q_d^T,M_d^T,M_d^T)
        \right), \\
        z_d^T &=
        \operatorname{LN}\!\left(
            u_d+\phi(u_d)
        \right),
    \end{aligned}
    \label{eq:teacher_fusion}
\end{equation}
where $\operatorname{Attn}$ denotes multi-head cross-attention,
$\phi$ is a two-layer feed-forward network with GELU activations,
and $u_d$ is an intermediate fused feature.
The four fused representations and geometric summary
feature are then fed into the MAMT PQS module
for patch quality prediction.

\textbf{Quality Prediction and MAMT Training.}
MAMT adopts the same PQS architecture as MDGQA-Net,
but the two networks use independent parameters.
In the MAMT PQS module, we aggregate the four fused representations
$z_d^T$ and the geometric summary feature $G_{\mathrm{pool}}^T$
according to Eqs.~\eqref{eq:overall_attention}
and~\eqref{eq:overall_fusion} to obtain the overall quality representation
$h_{\mathrm{agg}}^T$.
Each dimension-specific prediction head takes the corresponding fused
representation as input, while the overall quality head takes
the aggregated representation.
They predict
$\hat y_d^T=\sigma(H_d^T(z_d^T))$
and
$\hat y_{\mathrm{ovr}}^T=
\sigma(H_{\mathrm{ovr}}^T(h_{\mathrm{agg}}^T))$,
respectively.

We jointly supervise these predictions using the annotations for the four
dimensions and the comprehensive score annotations in MDG-Set.
Denoting these two types of labels, normalized to $[0,1]$, by
$y_d$ and $y_{\mathrm{sum}}$, respectively,
we optimize the following teacher training objective:
\begin{equation}
    \mathcal L_T =
    \sum_{d\in\mathcal D}\ell(\hat y_d^T,y_d)
    +\ell(\hat y_{\mathrm{ovr}}^T,y_{\mathrm{sum}}),
    \label{eq:teacher_loss}
\end{equation}
where $\ell$ is the Smooth-$L_1$ regression loss,
and each loss term is averaged over the training samples.
This objective jointly learns dimension-specific quality predictions and
the mapping from the four dimension-specific representations and pooled
geometric context to overall quality.
During teacher training, we freeze the image encoder, text encoder, and CSGE,
and jointly optimize the feature projections, cross-modal fusion module,
and PQS module.

\textbf{Distillation to MDGQA-Net.}
We freeze the trained MAMT to provide distillation targets and
initialize the MDGQA-Net geometric encoder with the pretrained
CSGE parameters.
During patch-level student training, we jointly optimize all
CSGE parameters, the PQS module, and the feature alignment
transformation $\psi$.
We train MDGQA-Net with the following objective:
\begin{equation}
    \mathcal L_S =
    \mathcal L_{\mathrm{label}}
    + \lambda_f\mathcal L_{\mathrm{feat}}
    + \lambda_s\mathcal L_{\mathrm{score}},
    \label{eq:student_loss}
\end{equation}
where $\mathcal L_{\mathrm{label}}$ is obtained by replacing
the teacher predictions in Eq.~\eqref{eq:teacher_loss}
with the corresponding student predictions.
For feature distillation, we compute $\mathcal L_{\mathrm{feat}}$
by averaging $1-\cos(\psi(z_d^S),z_d^T)$ over valid sample--dimension
pairs with available scoring rationales.
Here, $\psi$ consists of a linear layer followed by layer normalization.
For score distillation, we define $\mathcal L_{\mathrm{score}}$
as the Smooth-$L_1$ loss between the MAMT and MDGQA-Net predictions
for the four dimensions and overall quality.
The weights $\lambda_f$ and $\lambda_s$ balance the two distillation losses.
\section{Experiments}
\label{sec:experiments}

\subsection{Experimental Settings}
\label{sec:parameter_settings}
\label{sec:dataset}

We conduct experiments on the constructed MDG-Set, which is split by source point cloud into training and test sets at a ratio of $2:1$. 
Each point cloud is partitioned into $K = 16$ overlapping local patches of $N = 4,096$ points, and six $224 \times 224$ orthographic views are rendered per patch during training. 
In MDGQA-Net, the CSGE backbone uses neighborhood sizes $n_{\mathrm{nbr}} \in \{8,16,32\}$ with feature dimension $D = 256$ and four attention heads, while MAMT employs frozen CLIP ViT-L/14 encoders~\cite{radford2021learning}. 
All models are trained using AdamW~\cite{loshchilov2017decoupled} on four NVIDIA A800 (80\,GB) GPUs, with global batch sizes of 64 for MAMT and 96 for MDGQA-Net. 
The learning rates for MAMT, CSGE, and the remaining modules during distillation are set to $2 \times 10^{-4}$, $2 \times 10^{-5}$, and $10^{-4}$, respectively.
We set $\lambda_f=0.1$, $\lambda_s=1.0$,
$\lambda_{\mathrm{rank}}=0.005$, and $\lambda_w=0.1$.

\subsection{Validity of the MLLM-Annotated Dataset}
\label{sec:lmm_dataset_validity}

To verify whether the MLLM annotations in MDG-Set align with human visual perception, we conduct a subjective study across multiple noise types and quality dimensions. 
Specifically, we randomly sample 360 patches from the test set, with 90 patches per noise type (Gaussian, impulse, uniform, and mixed noise). 
Within each noise type, the sampled patches evenly cover all five noise intensity levels and three denoising methods.
We recruit 15 participants to independently rate each patch across the four geometric dimensions and overall quality using the same paired multi-view projections and scoring criteria as the MLLM. 
For each patch and dimension, we discard the highest and lowest ratings and average the remaining ones to obtain the human reference score. We then evaluate the agreement between the MLLM annotations and human scores using the Pearson Linear Correlation Coefficient (PLCC) and Spearman Rank Order Correlation Coefficient (SRCC).

As shown in the MLLM--Human columns of Table~\ref{tab:agreement}, the MLLM annotations exhibit strong linear and rank correlations with human judgments across all four noise types and five evaluation dimensions. Specifically, they achieve macro-average PLCC and SRCC values of 0.9628 and 0.9499, respectively. 
Guided by our structured prompt and paired multi-view comparisons, the MLLM captures fine-grained geometric defects in close agreement with human perception. This confirms that MDG-Set provides reliable supervision for multi-dimensional quality learning.

\begin{table}[t]
    \centering
    \caption{Pairwise correlations among MLLM scores, MDGQA-Net predictions, and human MOS on MDG-Set.}
    \label{tab:agreement}
    \footnotesize
    \setlength{\tabcolsep}{2pt}
    \renewcommand{\arraystretch}{1.05}
    \resizebox{\columnwidth}{!}{%
    \begin{tabular}{@{}llrrrrrr@{}}
        \toprule
        Noise & Quality
        & \multicolumn{2}{c}{MLLM--Human}
        & \multicolumn{2}{c}{Ours--MLLM}
        & \multicolumn{2}{c}{Ours--Human} \\
        \cmidrule(lr){3-4}\cmidrule(lr){5-6}\cmidrule(lr){7-8}
        & & PLCC $\uparrow$ & SRCC $\uparrow$
          & PLCC $\uparrow$ & SRCC $\uparrow$
          & PLCC $\uparrow$ & SRCC $\uparrow$ \\
        \midrule
        Gaussian & Cln. & 0.9619 & 0.9583 & 0.8958 & 0.8608 & 0.9069 & 0.8556 \\
                 & Str. & 0.9661 & 0.9511 & 0.9086 & 0.7545 & 0.8912 & 0.8351 \\
                 & Sur. & 0.9680 & 0.9494 & 0.9324 & 0.7840 & 0.9294 & 0.8050 \\
                 & Smp. & 0.9599 & 0.9544 & 0.8558 & 0.7837 & 0.8571 & 0.7748 \\
                 & Ovr. & 0.9645 & 0.9560 & 0.9099 & 0.8416 & 0.8798 & 0.8770 \\
        \midrule
        Impulse  & Cln. & 0.9670 & 0.9476 & 0.9683 & 0.9041 & 0.8984 & 0.8741 \\
                 & Str. & 0.9583 & 0.9380 & 0.9344 & 0.8713 & 0.9129 & 0.7956 \\
                 & Sur. & 0.9604 & 0.9358 & 0.9475 & 0.9198 & 0.8245 & 0.8064 \\
                 & Smp. & 0.9548 & 0.9460 & 0.8355 & 0.6746 & 0.9059 & 0.7688 \\
                 & Ovr. & 0.9631 & 0.9440 & 0.9519 & 0.8950 & 0.8380 & 0.7960 \\
        \midrule
        Uniform  & Cln. & 0.9618 & 0.9589 & 0.8958 & 0.8566 & 0.9481 & 0.8842 \\
                 & Str. & 0.9654 & 0.9521 & 0.9077 & 0.7743 & 0.8452 & 0.8298 \\
                 & Sur. & 0.9673 & 0.9491 & 0.9203 & 0.7914 & 0.8956 & 0.7836 \\
                 & Smp. & 0.9594 & 0.9552 & 0.8576 & 0.8036 & 0.9103 & 0.8558 \\
                 & Ovr. & 0.9636 & 0.9570 & 0.8924 & 0.8255 & 0.8275 & 0.7642 \\
        \midrule
        Mixed    & Cln. & 0.9671 & 0.9429 & 0.9694 & 0.8912 & 0.9092 & 0.8644 \\
                 & Str. & 0.9613 & 0.9533 & 0.8943 & 0.7982 & 0.8671 & 0.8001 \\
                 & Sur. & 0.9634 & 0.9479 & 0.9020 & 0.7872 & 0.8136 & 0.8035 \\
                 & Smp. & 0.9576 & 0.9497 & 0.8535 & 0.7671 & 0.7546 & 0.7805 \\
                 & Ovr. & 0.9648 & 0.9515 & 0.9230 & 0.8177 & 0.8402 & 0.8027 \\
        \midrule
        \multicolumn{2}{@{}l}{\textbf{Macro average}}
        & \textbf{0.9628} & \textbf{0.9499}
        & \textbf{0.9078} & \textbf{0.8201}
        & \textbf{0.8728} & \textbf{0.8179} \\
        \bottomrule
    \end{tabular}%
    }
\end{table}

\begin{figure*}[t]
    \centering
    \includegraphics[width=\textwidth]{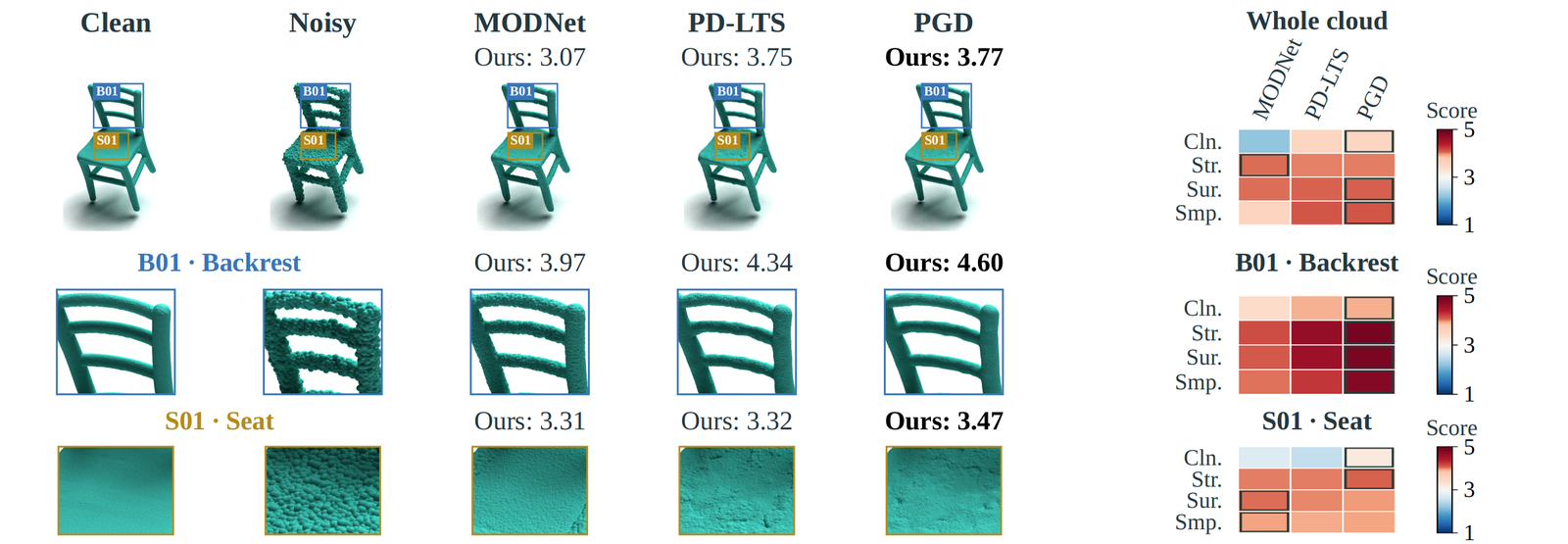}
    \caption{Global and local assessment of a \textit{chair}, showing the clean reference, noisy input, and MODNet, PD-LTS, and PGD results. Blue and orange boxes mark backrest patch B01 and seat patch S01, respectively.}
    \label{fig:qa_patches}
\end{figure*}

\begin{figure*}[t]
    \centering
    \includegraphics[width=\textwidth]{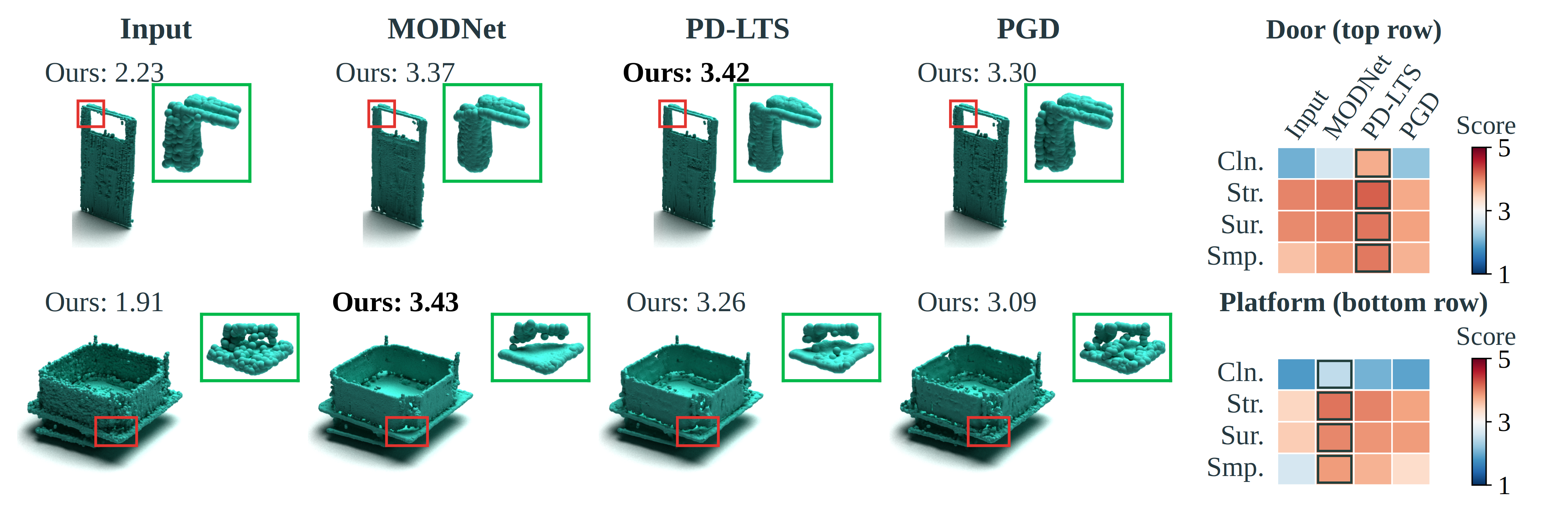}
    \caption{Qualitative and quantitative comparisons on real-world scans of a door frame (top) and a platform (bottom).}
    \label{fig:door_platform_right_gradient}
\end{figure*}
\subsection{Performance on Synthetic Datasets}
\label{sec:quality_assessment}
\textbf{Monotonicity under controlled degradation levels.}
We first examine whether MDGQA-Net assigns lower quality scores as noise intensity increases.
For each evaluated patch and noise type, we form all ten pairs among the five noise intensity levels, treating the lower-noise sample in each pair as the higher-quality one.
The pairwise ranking accuracy is defined as:
\begin{equation}
    \mathrm{Acc}
= \frac{1}{N_{\mathrm{pair}}}
  \sum_{i=1}^{N_{\mathrm{pair}}}
  \mathbb{I}\!\left[
    s(P_i^{\mathrm{low}}) > s(P_i^{\mathrm{high}})
  \right] \times 100\%.
    \label{eq:ranking_accuracy}
\end{equation}
where $N_{\mathrm{pair}}$ is the total number of evaluated pairs,
$P_i^{\mathrm{low}}$ and $P_i^{\mathrm{high}}$ denote the samples
with lower and higher noise intensities in the $i$-th pair,
respectively, $s(\cdot)$ is the predicted quality score,
and $\mathbb{I}[\cdot]$ is the indicator function.

We compare MDGQA-Net with the no-reference baseline UGD~\cite{su2026ugd} and seven full-reference geometric metrics.
These metrics include point-to-point (po2po) and point-to-plane (po2pl) distances~\cite{tian2017geometric}.
Inspired by normal-based quality assessment, we also measure plane-to-plane (pl2pl) differences using angles between matched normals.
We evaluate each using PSNR and Hausdorff-type (HD)~\cite{aspert2002mesh} measures and also report CD~\cite{luo2021score}.
All full-reference metrics require the clean ground-truth point cloud as a reference, where higher PSNR and lower HD/CD indicate better quality.

As shown in Table~\ref{tab:qa_ranking}, MDGQA-Net achieves a mean ranking accuracy of 94.41\% for overall quality, compared with 77.97\% for UGD and 99.84--100.00\% for the full-reference PSNR and CD metrics.
All four dimension-specific scores achieve mean ranking accuracies above 92.9\%.
Under mixed noise, MDGQA-Net reaches an overall ranking accuracy of 96.38\%, substantially outperforming UGD (44.62\%).
These results show that MDGQA-Net reliably distinguishes different levels of geometric degradation under synthetic noise without clean references.

\begin{table}[!t]
    \centering
    \caption{Pairwise ranking accuracy based on known noise levels (\%). GN, IN, UN, and MN denote Gaussian, impulse, uniform, and mixed noise, respectively.}
    \label{tab:qa_ranking}
    \footnotesize
    \setlength{\tabcolsep}{3.5pt}
    \renewcommand{\arraystretch}{1.12}
    \resizebox{\columnwidth}{!}{%
        \begin{tabular}{@{}llrrrrr@{}}
            \toprule
            Type & Metric & GN & IN & UN & MN & Mean \\
            \midrule
            & $\mathrm{po2po}_{\mathrm{PSNR}}$ & 100.00 & 100.00 & 100.00 & 100.00 & 100.00 \\
            & $\mathrm{po2po}_{\mathrm{HD}}$   & 99.50  & 39.25  & 100.00 & 100.00 & 84.69  \\
            & $\mathrm{po2pl}_{\mathrm{PSNR}}$ & 100.00 & 100.00 & 100.00 & 100.00 & 100.00 \\
            Full-reference & $\mathrm{po2pl}_{\mathrm{HD}}$ & 99.38 & 42.25 & 100.00 & 99.75 & 85.34 \\
            & $\mathrm{pl2pl}_{\mathrm{PSNR}}$ & 99.88  & 100.00 & 99.88  & 99.62  & 99.84  \\
            & $\mathrm{pl2pl}_{\mathrm{HD}}$   & 86.25  & 58.75  & 83.00  & 77.00  & 76.25  \\
            & CD                               & 100.00 & 100.00 & 100.00 & 100.00 & 100.00 \\
            \midrule
            & UGD
             & 91.50  & 83.50  & 92.25  & 44.62  & 77.97  \\
            & Ours (Overall)                   & 98.88  & 83.12  & 99.25  & 96.38  & \textbf{94.41} \\
            \raisebox{-0.5\normalbaselineskip}[0pt][0pt]{No-reference}
            & \hspace{0.4em}Cleanliness        & 98.75  & \textbf{86.50} & 99.25 & \textbf{96.88} & \textbf{95.34} \\
            & \hspace{0.4em}Structural fidelity& 98.88  & 81.62  & 99.25  & 96.12  & 93.97  \\
            & \hspace{0.4em}Surface fidelity   & 99.12  & 79.12  & \textbf{99.38} & 95.62 & 93.31 \\
            & \hspace{0.4em}Sampling regularity& \textbf{99.25} & 77.88 & 99.12 & 95.62 & 92.97 \\
            \bottomrule
        \end{tabular}%
    }
\end{table}

\textbf{Interpretability through multi-dimensional and fine-grained assessment.}
Figure~\ref{fig:qa_patches} illustrates how our multidimensional and patch-level assessments on \textit{chair} overcome the limitations of single-score evaluation. 
At the point cloud level, PGD achieves the highest overall score by effectively suppressing residual noise across the point cloud. Meanwhile, the dimension-specific scores reveal the trade-offs between noise removal and geometric preservation among different denoisers. 
At the patch level, PGD receives higher overall scores in both the backrest patch B01 and the seat patch S01. However, MODNet achieves a higher surface fidelity score in the flat seat region S01 by avoiding local surface shrinkage. 
These results show that MDGQA-Net disentangles distinct geometric attributes and pinpoints spatially non-uniform defects that a single global metric obscures.

\subsection{Generalization Evaluation}
\label{sec:generalization_qualitative}

\textbf{Multi-dimensional assessment of denoised point clouds.}
To verify whether MDGQA-Net generalizes to unseen point clouds and complex quality variations induced by different denoising algorithms (MODNet, PD-LTS, and PGD), we compare its predictions against both the MLLM annotations (Ours--MLLM) and human reference scores (Ours--Human) in Table~\ref{tab:agreement}. 
Across the four noise types and five dimensions, MDGQA-Net achieves a macro-average PLCC/SRCC of 0.9078/0.8201 with the MLLM annotations and 0.8728/0.8179 with human judgments. 
Through multimodal feature and score distillation, MDGQA-Net captures fine-grained geometric differences among diverse denoising outputs and aligns well with human perception. 

\textbf{Generalization to real-world scans.}
To further evaluate generalization to real sensor noise, we directly apply the trained MDGQA-Net without fine-tuning to real-world indoor 3D scans from the LiDAR-Net dataset~\cite{guo2024lidar}.
Since clean reference point clouds are unavailable, full-reference geometric metrics cannot be computed in this setting.
Figure~\ref{fig:door_platform_right_gradient} presents two representative scenes: a door frame (top) and a platform (bottom). The enlarged views highlight local geometric structures, while the right-hand color bars indicate our predicted global quality scores.

In the door-frame scene, PD-LTS suppresses scattered noisy protrusions near the corner while preserving a clean beam--post junction. In contrast, the raw input and the other denoising results retain visible surface roughness.
Consistent with these visual observations, MDGQA-Net assigns PD-LTS the highest overall quality score.
In the platform scene, MODNet and PD-LTS produce smoother planar surfaces and sharper bottom edges than the noisy input and PGD result, receiving higher predicted scores.
These qualitative results show that MDGQA-Net effectively distinguishes geometric quality differences on unseen real-world scans without clean references.

\subsection{Ablation Studies}
\label{sec:ablation_studies}

To validate the effectiveness of our multimodal distillation strategy and each modality in MAMT, we compare the with-teacher variants (Full, w/o Image, and w/o Reason) against the w/o MAMT baseline in Table~\ref{tab:ablation_components}. Specifically, w/o Image removes the 2D multi-view visual features from MAMT, and w/o Reason removes the textual scoring rationales. In the w/o MAMT setting, MDGQA-Net is trained directly on the quality labels without MAMT or distillation.

Within the with-teacher paradigm, removing either the 2D projections (w/o Image, 0.8802/0.7432) or the textual rationales (w/o Reason, 0.8811/0.7703) degrades performance compared with the full model (0.9078/0.8201). This confirms that 2D visual cues and textual scoring rationales provide complementary supervision for learning discriminative dimension-specific representations. 
Furthermore, removing MAMT and its distillation supervision (w/o MAMT) lowers the macro-average PLCC/SRCC to 0.8756/0.7498. This demonstrates that feature and score distillation from MAMT effectively transfers cross-modal quality knowledge that is difficult to learn from 3D coordinates and scalar labels alone.

\begin{table}[!t]
    \centering
    \caption{Ablation study on MAMT and its input modalities.}
    \label{tab:ablation_components}
    \small
    \setlength{\tabcolsep}{4pt}
    \renewcommand{\arraystretch}{1.12}
    \begin{tabular*}{\columnwidth}{@{\extracolsep{\fill}}llrr@{}}
        \toprule
        Paradigm & Variant & PLCC $\uparrow$ & SRCC $\uparrow$ \\
        \midrule
        w/o MAMT     & --         & 0.8756          & 0.7498          \\
        \midrule
                     & w/o Image  & 0.8802          & 0.7432          \\
        with-MAMT & w/o Reason & 0.8811          & 0.7703          \\
                     & Full       & \textbf{0.9078} & \textbf{0.8201} \\
        \bottomrule
    \end{tabular*}
\end{table}

\section{Conclusion}
\label{sec:conclusion}

We proposed MDGQA-Net, a no-reference network for multi-dimensional geometric quality assessment of denoised point clouds. 
Unlike single-score evaluation, MDGQA-Net assesses geometric attributes at both patch and cloud levels, revealing local defects and their
spatial distribution. 
To support its training, we constructed MDG-Set with MLLM-annotated quality
scores and textual rationales, and developed a multimodal
teacher MAMT that transfers geometric, visual, and textual rationales through feature and score distillation.
Experiments demonstrate that MDGQA-Net provides fine-grained geometric quality assessments, enabling the comparison of denoising methods and identification of regions and attributes requiring improvement.
Such diagnostic feedback can guide the development of better denoising algorithms. 
We hope to further explore the potential of MDGQA-Net to guide point cloud optimization in future work.

\section*{LLM Usage Statement}
We used Qwen3.7-Plus to generate multidimensional
quality annotations and scoring rationales for
MDG-Set, as described in the paper. We also used
ChatGPT (OpenAI, GPT-6 Astra) to assist with
manuscript writing and polishing, as well as
code development and review. The authors take
full responsibility for the manuscript, code,
and experimental results.

{
    \small
    \bibliographystyle{unsrtnat}
    \bibliography{main}
}


\end{document}